\documentclass[10pt,conference]{IEEEtran}
\IEEEoverridecommandlockouts
\usepackage{cite}
\usepackage{amsmath,amssymb,amsfonts}
\usepackage{algorithmic}
\usepackage{graphicx}
\usepackage{textcomp}
\usepackage{xcolor}
\usepackage{multirow}
\usepackage{booktabs}
\usepackage{subcaption}
\usepackage{url}
\def\BibTeX{{\rm B\kern-.05em{\sc i\kern-.025em b}\kern-.08em
    T\kern-.1667em\lower.7ex\hbox{E}\kern-.125emX}}
\begin{document}

% \title{CMDiff: Cross Modality Guided Thermal Super-Resolution with Diffusion Models}

% 在 \begin{document} 之后，\maketitle 之前添加
\IEEEoverridecommandlockouts

\title{CMDiff: Cross Modality Guidance for Guided Thermal Super-Resolution with Diffusion Models}

\author{
    \IEEEauthorblockN{
        Jiangcong Xu\textsuperscript{1}, 
        Hui Li\textsuperscript{1, *}, 
        Chunyang Cheng\textsuperscript{1}, 
        Zhongwei Shen\textsuperscript{2}, 
        Xiaoqing Luo\textsuperscript{1},  \\
        Kezierbieke Gulimila\textsuperscript{3}, 
        Xiaoning Song\textsuperscript{1}, 
        Xiao-Jun Wu\textsuperscript{1}
    }
    \IEEEauthorblockA{\textsuperscript{1}Jiangnan University, Wuxi, China}
    \IEEEauthorblockA{\textsuperscript{2}Suzhou University of Science and Technology, Suzhou, China}
    \IEEEauthorblockA{\textsuperscript{3}Xinjiang Agricultural University, Urumqi, China}
    
    \thanks{*Corresponding author: lihui.cv@jiangnan.edu.cn}
}

\maketitle

\begin{abstract}
Guided Thermal Super-Resolution (GTSR) is a critical task for recovering high-fidelity thermal details by leveraging auxiliary high-resolution visible guidance. However, existing methods often struggle with the modality gap, leading to suboptimal texture transfer or thermal feature distortion. In this paper, we propose a diffusion framework for GTSR that leverages the rich generative priors of a pre-trained diffusion model. Unlike traditional text-to-image pipelines, we introduce a CLIP-based semantic projection layer that extracts global contextual information directly from visible images, replacing text prompts to mitigate modality-mismatched hallucinations. To further inject fine-grained structural details, we design a Latent Enhancement Module that adaptively harmonizes HR visible features with low-resolution thermal features within the latent space. Extensive experiments demonstrate that our approach surpasses state-of-the-art GTSR methods, achieving superior perceptual quality and structural fidelity. Code will be available on \url{https://github.com/xjcong404/CMDiff}.
\end{abstract}


\section{Introduction}
Guided Thermal Super-Resolution aims to reconstruct high-resolution (HR) thermal images from low-resolution (LR) inputs by leveraging the structural and textural priors available in visible light images. Unlike Single Image Super-Resolution (SISR), GTSR must bridge the significant domain gap between the thermal and visible spectra while ensuring that the heat distribution of the original thermal signal remains intact.

Traditionally, GTSR has been treated as a regression problem\cite{dong2015image}, with neural networks learning a direct mapping from LR-thermal/HR-visible pairs to HR-thermal outputs. While these methods achieve competitive scores in objective metrics such as PSNR and SSIM\cite{Blau_2018_CVPR}, they often suffer from oversmoothing and fail to recover the high-frequency details essential for applications like night vision or industrial inspection. Recent advancements in generative models, particularly diffusion models\cite{labs2025flux}, have revolutionized image synthesis by shifting the focus from pixel-wise accuracy to perceptual realism.

\begin{figure}[ht]
    \centering
    \includegraphics[width=\linewidth]{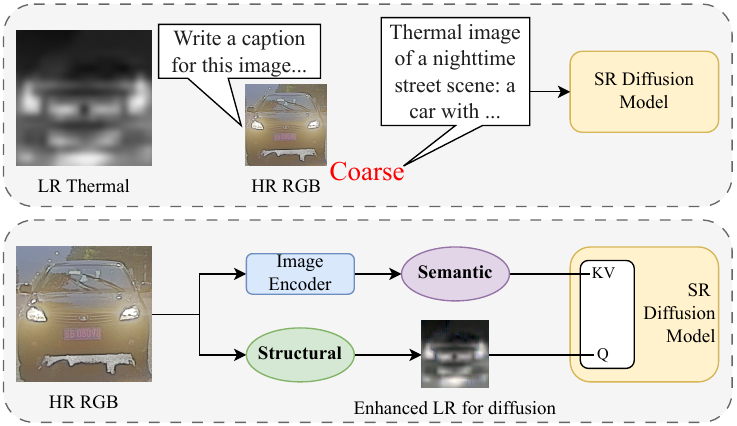}
    \caption{Unlike text-prompt-driven approaches which lacks spatial precision, our method leverages a dual-stream visible guidance system. The semantic path ensures category-level consistency, while the structural path injects geometric priors directly in the latent space. Together, they allow the diffusion model to reconstruct high-fidelity details with structural integrity.}
    \label{fig1}
\end{figure}

However, relying on textual prompts for guided super-resolution introduces a spatial-semantic bottleneck\cite{Chen_2024_CVPR}. While text can describe the global category of a scene, it lacks the capacity to represent the precise spatial relationships and local texture variations required for high-fidelity reconstruction. For instance, a caption like "a heat engine in a factory" provides no guidance on the specific contours of a bolt or the sharp edge of a radiator. Text-driven methods often result in semantic hallucinations\cite{yang2024pixel} — generating textures that are plausible for the category but spatially inaccurate for the specific instance. In the context of thermal imaging, such inaccuracies can lead to the loss of critical thermal anomalies.

To overcome these limitations, we propose a diffusion-based framework. Instead of converting the visible light guidance into a restrictive textual description, we utilize a pretrained image encoder and a projection layer to extract HR features from the visible image. These features are injected into a pre-trained diffusion model as a replacement for the text prompt embedding. By treating the visible image as a continuous visual prompt, our model preserves the spatial-structural integrity of the scene. Simultaneously, the thermal image is fed through a VAE encoder and treated as an additional conditioning input to ensure that the generated HR output remains grounded in the original thermal distribution.

The main contributions of this work are summarized as follows:
\begin{itemize}
    \item The diffusion pipeline is redesigned by substituting conventional text prompts with projected image embeddings. This structural modification enables a more direct and spatially-aware semantic guidance system for Guided Thermal Super-Resolution, effectively bypassing the semantic ambiguity of natural language.
    \item A Latent Enhancement Module is introduced to adaptively fuse visible and thermal features within the latent space. Through this strategy, fine-grained geometric details are effectively recovered without compromising the inherent radiometric characteristics of the thermal modality.
    \item The generative power of pre-trained models is maintained despite the integration of the proposed modules. By requiring minimal architectural modifications, a scalable and efficient solution is offered for high-performance thermal imaging tasks.
\end{itemize}

\section{Related Work}
\subsection{Generative Prior Super-Resolution}
Recent advancements in super-resolution have increasingly shifted from traditional regression-based methods to leveraging the rich semantic priors of generative models\cite{yue2023resshift,wang2024sinsr}. Early breakthroughs such as LDMSR\cite{rombach2022high} and StableSR\cite{wang2024exploiting} demonstrated that pre-trained latent diffusion models could bridge the gap between low-resolution inputs and photorealistic HR outputs by utilizing learned natural image statistics. Furthermore, frameworks like ControlNet\cite{zhang2023adding} and IP-Adapter\cite{ye2023ip} introduced secondary conditioning mechanisms, enabling diffusion models to perform cross-modality image translation and downstream tasks with enhanced spatial control.

To fully exploit these priors, several recent works have integrated text-to-image diffusion models into the SR pipeline by employing textual descriptors as guidance. For instance, PASD\cite{yang2024pixel} utilizes image content descriptions, while SeeSR\cite{wu2024seesr} combines context and degradation prompts to refine the denoising process. These text-driven approaches have achieved superior realism compared to direct fine-tuning methods and introduced a new dimension of multi-faceted output control\cite{gandikota2024text}.

However, a fundamental limitation persists: text prompts are inherently non-spatial and semantically ambiguous when describing fine-grained geometric details\cite{chen2024spatialvlm}. As shown in recent studies\cite{liu2023visual}, textual information provides a "global" prior that struggles to guide "local" pixel-wise reconstruction, often leading to semantic hallucinations where textures are plausible but spatially misplaced. In the context of GTSR, where precise structural alignment between visible and thermal modalities is critical, the "spatial-semantic bottleneck" of text-based prompting becomes a significant barrier.

\subsection{Guided Image Super-resolution}
Guided Image Super-Resolution aims to reconstruct a high-resolution target image by transferring structural and textural cues from a co-registered HR reference modality. Traditional guided image super-resolution methodologies are generally categorized into filter-based and optimization-based frameworks.

Filter-based methods utilize the HR reference as a spatial prior to preserve edge continuity in the target modality through joint filtering operations. Notable approaches include joint bilateral filters \cite{tomasi1998bilateral}, non-local means variants \cite{buades2005non}, and guided image filtering \cite{metzger2023guided}. To better handle modal discrepancies, robust iterations like static-and-dynamic guidance \cite{ham2017robust} employ optimization-derived kernels. While computationally efficient, these methods primarily rely on local intensity correlations and often struggle when faced with significant cross-modal intensity variations or complex spectral gaps.

Optimization-based methods treat the reconstruction as an energy minimization task, coupling a data fidelity term with structural regularizers that enforce spatial consistency based on the guide’s geometry. Common priors include Markov Random Fields \cite{diebel2005application} and non-local total variation \cite{park2011high}. Despite their mathematical rigor, these frameworks are inherently limited by handcrafted priors that fail to fully capture the complex, non-linear mappings between disparate modalities such as thermal and visible light.

Deep Learning-based Approaches have recently shifted the paradigm toward high-dimensional feature learning. Early architectures employed parallel VGG-like or U-Net branches to extract and fuse multi-scale features from both modalities. Contemporary designs have further integrated adaptive attention modules and dynamic convolutions to capture long-range pixel dependencies and contextual guidance while maintaining radiometric fidelity \cite{zhong2023deep}. However, most existing models are designed as deterministic regressors. These models often produce oversmoothed results in regions where the visible and thermal modalities are weakly correlated, as they lack the generative capacity to synthesize high-frequency textures.

Our work departs from these deterministic architectures by utilizing a generative diffusion backbone. Instead of using the guide image as a mere spatial filter or an auxiliary feature map, we utilize it as a continuous latent prompt. This allows the model to steer the powerful generative prior of a pre-trained diffusion model toward high-fidelity reconstruction, effectively bridging the gap between structural alignment and perceptual realism.

\section{Method}
\label{sec:method}
\begin{figure*}[htbp]
    \includegraphics[width=\linewidth]{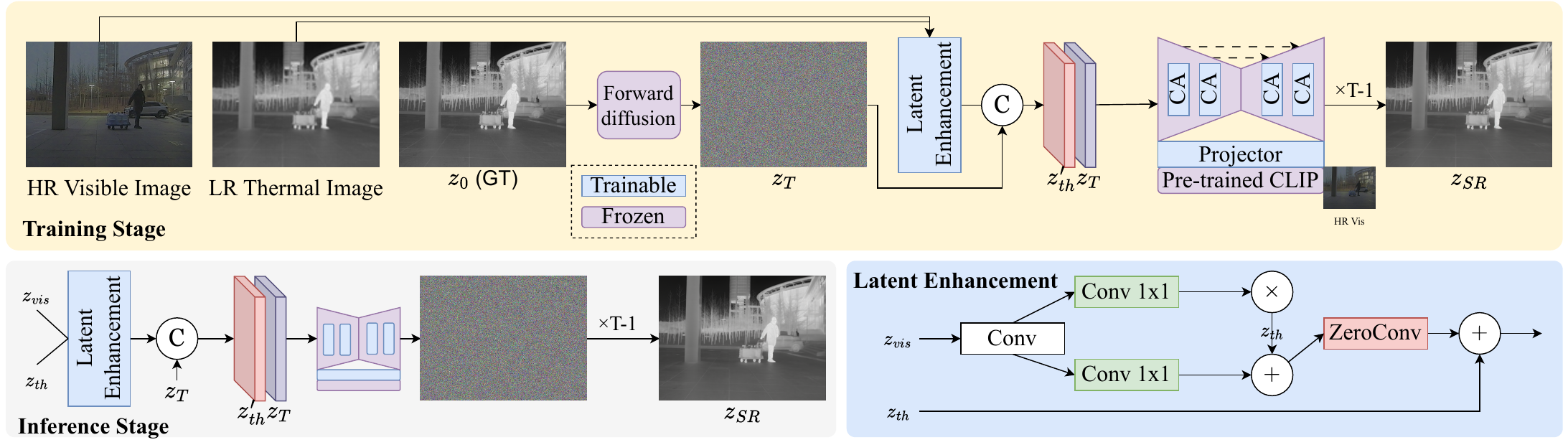}
    \caption{The framework of CMDiff. \(z_0\) and \(z_T\) represent the ground truth and the noisy output image with t timesteps. The forward diffusion process adds Gaussian noise to \(z_0\), and the backward diffusion process iteratively denoise. CLIP’s image encoder injects the content embedding extracted from the visible image into the diffusion process.} \label{fig:arch}
\end{figure*}

Guided thermal super-resolution aims to reconstruct a HR thermal image \(x\in\mathbb{R}^{M\times N}\) from a low-resolution thermal image \(x_{LR}\in\mathbb{R}^{m\times n}\), using a co-registered HR visible image \(G\in\mathbb{R}^{M\times N\times 3}\) of the same scene as guidance. Here \(M\times N\) and \(m\times n\) denote the spatial dimensions of the HR guided image and the low-resolution thermal image, respectively, with \(M\gg m\) and \(N\gg n\) in typical settings.

GTSR is an inherently ill-posed inverse problem. A single low-resolution thermal observation admits many plausible HR reconstructions, and purely generative solutions can produce visually plausible but inconsistent details. We consider the conditional distributions \(p(x | x_{LR})\)  and \(p(x | x_{LR}, G)\) . The auxiliary guidance modality \(G\) carries additional information about \(x\) that is absent from \(x_{LR}\), which reduces uncertainty about \(x\) in an information-theoretic sense. Because conditional mutual information is non‑negative, we have
\begin{align}
    I(x; G \mid x_{LR}) \;=\; H\big(p(x\mid x_{LR})\big) - H\big(p(x\mid x_{LR}, G)\big) \ge 0,
\end{align}
where H(·) denotes entropy. Rearranging yields
\begin{align}
    H\big(p(x\mid x_{LR})\big) \;\ge\; H\big(p(x\mid x_{LR}, G)\big),
\end{align}
so conditioning on the auxiliary modality cannot increase—and will generally reduce—the entropy of the posterior over HR images. 

Lower posterior entropy corresponds to reduced ambiguity: probability mass concentrates on reconstructions that are consistent with both the observed thermal data and the HR visible guide. Ideally, auxiliary modalities provide information complementary to the low-resolution input.  Reduced entropy alone does not guarantee sharper or perceptually superior images, but low‑uncertainty sampling from appropriately conditioned generative models often yields outputs with improved visual fidelity\cite{ho2022classifier}. Following a similar conditioning strategy to InstructPix2Pix\cite{brooks2023instructpix2pix}, the LR image is concatenated with a noisy latent vector sampled from the diffusion model, providing additional conditioning.

\subsection{Dual-Stream Conditioning}
\begin{figure*}[ht]
    \captionsetup[sub]{labelformat=empty}
    \centering
    \includegraphics[width=0.95\linewidth]{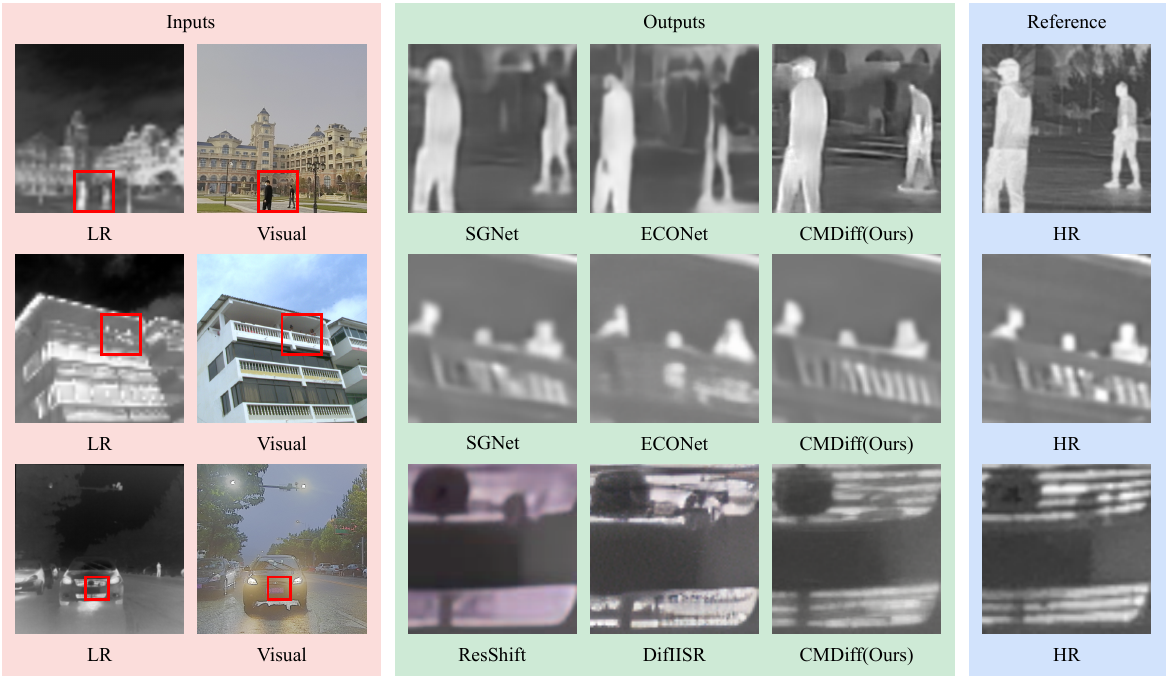}
    \caption{Visual results on the M3FD and CIDIS benchmarks. Rows 1–3 correspond to $\times16$, $\times8$, and $\times4$ upsampling scales. Results in the third row include a comparison with single-modality diffusion baselines.}
    \label{fig:results}
\end{figure*}

\begin{table*}[ht]
    \caption{Quantitative comparison between our proposed FuseTSR and state‑of‑the‑art approaches on the M3FD and CIDIS benchmark datasets for scale factors \(\times8, \times16\). We use three metrics PSNR, SSIM, LPIPS. The best and second‑best values are \textbf{bold} and \underline{underlined}, respectively.}
    \centering
    \begin{tabular}{c l c c c c c c c}
        \toprule
        \multirow{2}{*}{Scale} &
        \multirow{2}{*}{Method} &
        \multicolumn{3}{c}{M3FD} &
        \multicolumn{3}{c}{CIDIS} &
        \\
        \cmidrule(r){3-5} \cmidrule(r){6-8}
        &
        &
        PSNR$\uparrow$ & SSIM$\uparrow$ & LPIPS$\downarrow$ &
        PSNR$\uparrow$ & SSIM$\uparrow$ & LPIPS$\downarrow$ \\
        \midrule
        \multirow{10}{*}{$\times8$}
        & Bicubic &
          25.64 & 0.7696 & 0.4579 &
          25.17 & 0.7741 & 0.4464 \\
        & SVLRM\cite{dong2021learning} &
          26.52 & 0.7992 & 0.3915 &
          23.86 & 0.7434 & 0.4049 \\
        & DKN\cite{kim2021deformable} &
          27.91 & 0.8277 & 0.3626 &
          26.06 & 0.7539 & 0.3919 \\
        & JIIF\cite{tang2021joint} &
          27.75 & 0.8441 & 0.3028 &
          26.67 & 0.7401 & 0.3768 \\
        & AHMF\cite{AHMF} &
          28.47 & 0.8342 & 0.3149 &
          26.74 & 0.8223 & 0.3959 \\
        & DAGF\cite{zhong2023deep} &
          28.54 & 0.8382 & 0.3469 &
          26.66 & 0.8271 & 0.3247 \\
        & CoReFusion\cite{kasliwal2023corefusion} &
          29.32 & 0.8413 & 0.3126 &
          27.89 & 0.8322 & 0.3472 \\
        & SGNet\cite{wang2024sgnet} &
          29.27 & 0.8443 & 0.3184 &
          28.12 & 0.8217 & 0.3372 \\
        & ECONet\cite{mehri2025edge} &
          \underline{29.34} & \underline{0.8673} & \underline{0.2817} &
          \underline{28.72} & \textbf{0.8576} & \underline{0.3110} \\
        & CMDiff &
          \textbf{30.15} & \textbf{0.8962} & \textbf{0.2324} &
          \textbf{28.85} & \underline{0.8468} & \textbf{0.2053} \\
        \midrule
        \multirow{10}{*}{$\times16$}
        & Bicubic &
          22.43 & 0.7056 & 0.5818 &
          22.04 & 0.6824 & 0.5905 \\
        & SVLRM\cite{dong2021learning} &
          23.22 & 0.7253 & 0.4727 &
          20.26 & 0.6697 & 0.4799 \\
        & DKN\cite{kim2021deformable} &
          24.58 & 0.7510 & 0.4210 &
          23.64 & 0.7141 & 0.4244 \\
        & JIIF\cite{tang2021joint} &
          25.47 & 0.7800 & 0.3618 &
          20.16 & 0.6662 & 0.4311 \\
        & AHMF\cite{AHMF} &
          25.36 & 0.7671 & 0.4234 &
          24.17 & 0.7580 & 0.4670 \\
        & DAGF\cite{zhong2023deep} &
          25.63 & 0.7823 & 0.4209 &
          23.64 & 0.7663 & 0.3976 \\
        & CoReFusion\cite{kasliwal2023corefusion} &
          25.41 & 0.7815 & 0.4111 &
          24.13 & 0.7760 & 0.3914 \\
        & SGNet\cite{wang2024sgnet} &
          25.93 & 0.7921 & 0.4359 &
          24.63 & 0.7790 & 0.3905 \\
        & ECONet\cite{mehri2025edge} &
          \underline{26.31} & \underline{0.8020} & \underline{0.3457} &
          \underline{24.87} & \textbf{0.7891} & \underline{0.3794} \\
        & CMDiff &
          \textbf{27.16} & \textbf{0.8105} & \textbf{0.3341} &
          \textbf{25.24} & \underline{0.7801} & \textbf{0.3153}\\
        \bottomrule
    \end{tabular}
    \label{tab:result}
\end{table*}

\begin{table}[h]
    \centering
    \caption{Comparison with diffusion-based methods on M3FD datasets \(\times4\)}
    \label{tab:diff}
    \begin{tabular}{lccc}
    \toprule
        Method & PSNR$\uparrow$ & SSIM$\uparrow$ & LPIPS$\downarrow$  \\
        \midrule
        ResShift\cite{yue2023resshift} & 30.21 & 0.8237 & 0.3018 \\
        DifIISR\cite{li2025difiisr} & \underline{32.14} & \underline{0.8575} & \underline{0.2631} \\
        CMDiff & \textbf{33.73} & \textbf{0.8962} & \textbf{0.1324} \\
        \bottomrule
    \end{tabular}

\end{table}

We introduce a diffusion network architecture illustrated in Fig. \ref{fig:arch}. Unlike recent methods such as ControlNet\cite{zhang2023adding} and IP-Adapter\cite{ye2023ip}, which duplicate network components for each modality and incur significant computational overhead. Our approach efficiently injects visual guidance into diffusion while avoiding the large computational cost of duplicating network components.

Unlike conventional diffusion-based SR methods that rely on textual descriptions to steer the generative prior, our architecture treats the HR visible guidance $G$ as a dense, non-symbolic prompt.

We utilize a pre-trained CLIP Image Encoder to extract a deep feature map $F_{vis} = \Phi_{CLIP}(G)$. While $F_{vis}$ contains rich semantic and structural information, its manifold differs from the latent space of the pretrained denoiser. To bridge this gap, we introduce a linear projection layer ($P$) that maps $F_{vis}$ into a sequence of visual tokens
\begin{align}
    C_{vis} = \text{LayerNorm}(W_{p} \cdot F_{vis} + b_{p}),
\end{align}
where $W_{p}$ is a learnable weight matrix designed to align the visual feature dimensionality with the denoiser’s cross-attention dimension. These tokens $C_{vis}$ entirely replace the standard text-prompt embeddings. By injecting these HR spatial tokens directly into the U-Net’s cross-attention layers, the model gains the ability to "see" the guidance image's geometry rather than "reading" its description.

To bridge the modality gap and prevent the dilution of intrinsic thermal characteristics and ensure that the output maintains the radiometric properties of the thermal source, we propose the Latent Enhancement Module (LEM). Unlike simple additive fusion, the LEM adaptively injects high-frequency geometric priors from the visible spectrum into the thermal latent space through a spatial feature transform mechanism.

The LR thermal image $x_{LR}$ is first upsampled to $M \times N$. Given the latent representation of the HR visible image $z_{vis}$ and the upsampled low-resolution thermal image $z_{th}$ via the pre-trained VAE encoder. The LEM utilizes a conditioning network $\Psi$ to extract spatially-aware modulation parameters from the visible latent:
\begin{align}
    (\gamma, \beta) = \Psi(z_{vis}),
\end{align}
where $\gamma$ and $\beta$ represent the learned scale and shift maps, respectively. These parameters are then used to perform pixel-wise affine transformation on the thermal latent, formulated as:
\begin{align}
    z'_{th} = z_{th} \odot (1 + \gamma) + \beta,
\end{align}
$\odot$ denotes element-wise multiplication. This gating-like mechanism ensures that visible-light cues—such as sharp edges and fine textures—are selectively transferred only to regions where they are physically consistent with the underlying heat distribution. This prevents projecting visible shadows into the thermal domain by allowing the network to suppress irrelevant visible features via the learned $\gamma$ map.

Finally, the enhanced thermal latent $z'_{th}$ is concatenated with the noisy latent $z_T$ along the channel dimension. The composite tensor $\mathbf{X}_{in} = [z_t, z'_{th}] \in \mathbb{R}^{(C+C) \times H \times W}$ serves as the input to the U-Net, enabling the generative process to be guided by both global semantic embeddings and dense spatial priors.

\subsection{Attention-Space Adaptation}
Directly injecting projected visual tokens into a frozen diffusion U-Net is suboptimal, as the pre-trained cross-attention layers were optimized for sparse, symbolic textual embeddings rather than dense, spatially-varying visual feature maps. To bridge this domain gap without sacrificing the powerful generative prior, we adopt an elective attention-space adaptation strategy.
Instead of a naive global update, we implement a targeted fine-tuning mechanism that strategically unfreezes specific components within the U-Net's transformer blocks. This localized gradient descent ensures that the model maintains natural image statistics while learning to interpret high-frequency cues from the visible guide.

Following our implementation logic, the parameters of the U-Net backbone—including the convolutional residual blocks and latent self-attention projections—are frozen. We specifically target the following components for optimization.
Cross-Attention is the primary gateway for multi-modal alignment. We unfreeze the Key ($W_k$) and Value ($W_v$) projection matrices to map the visual tokens $C_{vis}$ into the attention manifold. The operation is defined as:
\begin{align}
    \text{Attention}(Q, K, V) = \text{Softmax}\left(\frac{Q (W_k C_{vis})^T}{\sqrt{d}}\right) (W_v C_{vis}),
\end{align}
by updating only $W_k$ and $W_v$, we "teach" the denoiser to interpret visual geometry while the Query ($Q$), derived from the thermal latent, remains anchored to the pre-trained image prior.
We further unfreeze the Feed-Forward Networks (FFN) layers following each attention block. Since $C_{vis}$ introduces a higher information density than text, the FFN performs essential point-wise feature refinement, integrating the newly aligned cross-modal signals into the residual stream.

To maximize parameter efficiency, our strategy allows for depth-constrained adaptation. In our implementation, we prioritize the Down-sampling and Middle blocks, as these layers are responsible for processing the initial multi-scale structural encoding of the conditioning input. This constrained adaptation drastically reduces the trainable parameter count—enabling efficient training on smaller thermal-visible datasets—while preventing "catastrophic forgetting" of the natural image manifold.

% \begin{figure*}[ht]
%     \captionsetup[sub]{labelformat=empty}
%     \centering
%     % 共 9 张图，每张宽度 ≈ 0.11\textwidth（留一点间隙）
%     \foreach \img/\cap in {
%         {figs/m3fd/1710/gt.png}/{Image from M3FD dataset},
%         {figs/m3fd/1710/smallgt.png}/{HR},
%         {figs/m3fd/1710/dkn.png}/{DKN},
%         {figs/m3fd/1710/jiif.png}/{JIIF},
%         {figs/m3fd/1710/ahmf.png}/{AHMF},
%         {figs/m3fd/1710/dagf.png}/{DAGF},
%         {figs/m3fd/1710/sgnet.png}/{SGNet},
%         {figs/m3fd/1710/econet.png}/{ECONet},
%         {figs/m3fd/1710/ours.png}/{Ours}
%     }{
%         \begin{subfigure}[b]{0.108\textwidth}
%             \centering
%             \includegraphics[width=\linewidth]{\img}
%             \caption{\cap}
%         \end{subfigure}\hfill
%     }
%     \caption{Visual results on M3FD dataset.}
%     \label{fig:m3fd}
% \end{figure*}

\section{Experiments}
\subsubsection{Training Details}
Our model is initialized with the weights of a pretrained text-to-image model, with the same architecture and size as Stable Diffusion v2 \cite{rombach2022high}. The projector P is implemented as a linear layer followed by layernorm; the projected token length is matched to the SD cross-attention dimension. The training dataset consists of bicubic degraded images from the combined CoRPLE\cite{li2024contourlet} dataset, with corresponding 512 × 512 HR images as ground truth. We set the batch size to 4 and the learning rate to 1e-4. During testing, all benchmarks use a model checkpoint finetuned for 30k iterations. We use 30-step DDIM sampling, consistent with previous methods.

\subsubsection{Evaluation Details}
The model was evaluated using the M3FD \cite{liu2022target} and CIDIS \cite{rivadeneira2024dataset} datasets, which provide diverse thermal and visible-guidance scenarios. For a thorough evaluation, we report results on three distinct metrics: PSNR, SSIM, and LPIPS\cite{zhang2018perceptual} with VGG pre-trained network. Higher values indicate better performance for PSNR and SSIM, while lower values are preferable for LPIPS.

Our compared baselines comprise recent guided super-resolution methods and a simple bicubic upsampling baseline. The evaluated methods are: SVLRM\cite{dong2021learning}, DKN\cite{kim2021deformable}, JIIF\cite{tang2021joint}, AHMF\cite{AHMF}, DAGF\cite{zhong2023deep}, CoReFusion\cite{kasliwal2023corefusion}, SGNet\cite{wang2024sgnet}, and ECONet\cite{mehri2025edge}. 

For diffusion-based approaches, we evaluate two single-image super-resolution methods: ResShift\cite{yue2023resshift} and DifIISR\cite{li2025difiisr}.

\begin{figure*}[htbp]
    \includegraphics[width=\linewidth]{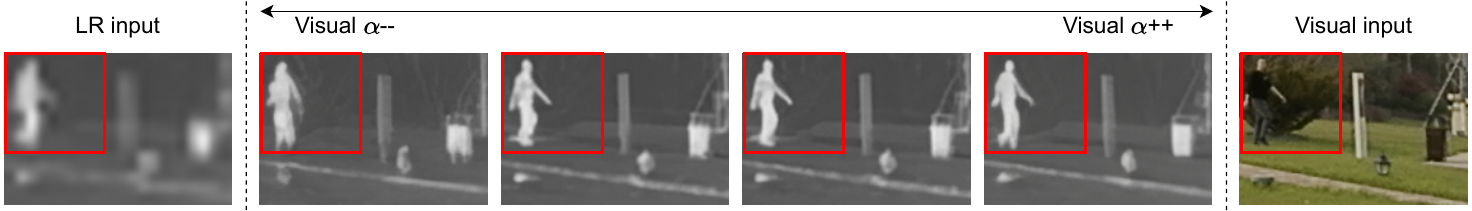}
    \caption{Influence of the guidance in LEM. The results demonstrate that our model can continuously modulate the intensity of visual information. Higher guidance strength leads to superior recovery of high-frequency textures and sharper structural boundaries.}
    \label{fig:abla2}
\end{figure*}

\subsection{Quantitative Results}
Table \ref{tab:result} presents the quantitative evaluation of our proposed method against several guided super-resolution frameworks. Several facts are worth noting: (1) Our method consistently achieves the best LPIPS scores across all scales and datasets. This superiority demonstrates that our model effectively captures high-frequency textures from the visible guidance, generating details that are more perceptually identical to the ground truth than previous single-modality or text-driven methods. (2) Even at the extreme $\times16$ scale, our model maintains its lead. This advantage stems from our dual-stream latent conditioning, which utilizes the photorealistic priors encapsulated in the pre-trained model while maintaining radiometric consistency via the latent branch.

As shown in Table \ref{tab:diff}, our method consistently outperforms diffusion-based single image super-resolution baselines. It is important to note an inherent imbalance in this comparison: while the diffusion baselines operate as single-modality models, our framework leverages a dual-stream input. This performance gap demonstrates that our approach successfully synergizes the generative power of diffusion models with the explicit structural cues of the HR reference. Our model achieves superior structural preservation and perceptual fidelity, effectively surpassing the limits of single-input generative reconstruction.

\begin{figure}[htbp]
    \centering
    \smallskip
    \begin{subfigure}[b]{0.3\linewidth}
      \centering
      \includegraphics[width=\textwidth]{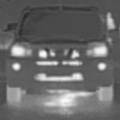}
      \caption{HR}
    \end{subfigure}
    \begin{subfigure}[b]{0.3\linewidth}
      \centering
      \includegraphics[width=\textwidth]{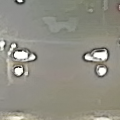}
      \caption{Visual Input} 
    \end{subfigure}
    
    \medskip % 垂直间距
    
    \begin{subfigure}[b]{0.3\linewidth}
      \centering
      \includegraphics[width=\textwidth]{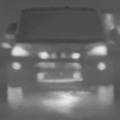}
      \caption{$w/o.$ Guidance}
    \end{subfigure}
    \begin{subfigure}[b]{0.3\linewidth}
      \centering
      \includegraphics[width=\textwidth]{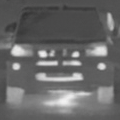}
      \caption{$w.$ Guidance}
    \end{subfigure}
    \caption{Visual results when (not) using visual semantic guidance \(\times8\)}
    \label{fig:ablaguide}
\end{figure}

\begin{table}[htbp]
    \centering
    \caption{Ablation of the impact of the iusal semantic guidance \(\times8\)}
    \begin{tabular}{cccc}
    \toprule
         & PSNR$\uparrow$ & SSIM$\uparrow$ & LPIPS$\downarrow$ \\
    \midrule
        $w/o.$ Guidance & 28.69 & 0.8542 & 0.3081 \\
        $w$ Guidance & \textbf{30.15} & \textbf{0.8962} & \textbf{0.2324} \\
    \bottomrule
    \end{tabular}
    
    \label{tab:ablavisual}
\end{table}

\subsubsection{Effect of Semantic Guidance}
To evaluate the efficacy of the HR semantic guidance derived from visible image guidance, we conducted an analysis by training a baseline model that omits the CLIP encoder and the linear projection layer. This baseline configuration utilizes an empty text-prompt token sequence as the sole conditioning input for the cross-attention layers.
In Table \ref{tab:ablavisual}, the inclusion of visual guidance yields superior performance across all evaluation metrics. Visual comparisons in Fig. \ref{fig:ablaguide} demonstrate that while the visible guidance may occasionally lack explicit structural boundaries for certain objects, it provides semantic cues for vehicle-specific components. By leveraging these semantic priors, the model successfully recovers the intricate textures of the front grille—a high-frequency detail that remains severely blurred in the w/o guidance baseline.

This observation underscores the efficacy of our CLIP-based projection layer: even in the absence of perfect edge alignment, the model utilizes extracted semantic context to synthesize plausible, high-fidelity textures that align with the underlying scene logic.

\subsubsection{Effect of Latent Enhancement Module}
To investigate the contribution of the Latent Enhancement Module, we introduce a tunable scale factor $\alpha$ during the inference stage. By varying $\alpha$, we can control the intensity of the information injected from the visible modality.
As illustrated in Fig. \ref{fig:abla2}, when $\alpha=0$, the model relies solely on the low-resolution thermal latent and the global CLIP semantic embedding. The resulting images often exhibit blurred edges and lack fine-grained textures. As $\alpha$ increases, sharp edges and intricate textures from the HR visible image are progressively and successfully hallucinated into the thermal domain.

\subsection{Qualitative Results}
Fig. \ref{fig:results} illustrates a visual comparison between our proposed framework and SOTA approaches, highlighting the advantages of shifting from traditional regression to diffusion guidance. While regression-based models frequently exhibit blurring artifacts near sharp intensity gradients, our model enables the denoiser to reconstruct clean boundaries without introducing spurious noise. This superiority is further evident when comparing our method to single-image diffusion-based baselines, as our model recovers significantly more details. For instance, in vehicle scenarios, it accurately reproduces high-frequency features—such as intricate front grille patterns—where other frameworks typically result in oversmoothed or blurred approximations.

By leveraging the robust generative priors of Stable Diffusion, our framework excels at synthesizing realistic high-frequency textures that substantially enhance the interpretability of thermal imagery. Even in instances where specific synthesized details vary from the ground truth due to the generative nature of the model, they maintain rigorous structural consistency with the HR visible guidance. This alignment ensures a more informative and perceptually coherent representation for human observers, successfully bridging the gap between structural fidelity and visual realism.

% The second example in Figure \ref{fig:m3fd} depicts a long-range shot affected by atmospheric turbulence and sensor noise. In this scenario, other methods struggle to distinguish between background noise and target features, often resulting in "semantically hollow" reconstructions. In contrast, our method generates clear human contours and distinct structural details. By aligning the high-resolution visible prior with the thermal latent space, the model successfully localizes and reconstructs fine-grained details even under severe degradation.
% Generalization across Modalities: These qualitative examples further validate the effectiveness of our dual-stream conditioning. By bypassing the "spatial-semantic bottleneck" of text-based diffusion, our framework achieves high-quality, hallucination-free reconstructions across diverse thermal imaging scenarios. For a more comprehensive visual analysis, please refer to the supplemental material.

\section{Conclusion}
This work introduces a diffusion-based framework for Guided Thermal Super-Resolution. By leveraging pretrained text-to-image models, our method allows visible cues to directly guide the denoising process. Our dual-stream conditioning architecture ensures high-fidelity reconstruction while maintaining the generative power of pre-trained models. Extensive evaluations demonstrate that our approach significantly outperforms SOTA methods. Furthermore, our framework provides a solution for high-performance thermal imaging, offering superior perceptual realism and structural integrity in complex cross-modal scenarios.

\section*{Acknowledgments}
This work was supported by the National Key Research and Development Program of China (2023YFE0116300), the National Natural Science Foundation of China (62202205, U25A20527, 62306203) and the Natural Science Foundation of Xinjiang Uygur Autonomous Region (2025D01A50).

\bibliographystyle{IEEEtran}
\bibliography{refs}

\end{document}